\documentclass{article}
\PassOptionsToPackage{numbers,sort&compress}{natbib}
\newif\ifworkshopreview
\workshopreviewfalse
\newif\ifsupplement
\supplementtrue
\usepackage[preprint]{neurips_2023}
\usepackage[T1]{fontenc}
\usepackage[utf8]{inputenc}
\usepackage{amsmath,amssymb,booktabs}
\usepackage{microtype}
\usepackage{tikz}
\usetikzlibrary{arrows.meta}
\usepackage[hidelinks]{hyperref}

\makeatletter
\renewcommand{\@notice}{}
\makeatother
\definecolor{ink}{HTML}{203548}
\definecolor{primary}{HTML}{006F78}
\definecolor{auxiliary}{HTML}{AB4B1A}
\newcommand{\ang}{\ensuremath{\,\text{\AA}}}
\newcommand{\ca}{\ensuremath{\mathrm{C}_{\alpha}}}
\newcommand{\pos}[1]{[#1]_{+}}
\newcommand{\aux}{\ensuremath{W_{\mathrm{aux}}}}
\newcommand{\ptloss}{\ensuremath{L_1}}
\newcommand{\papername}{Group-wise Geometric Guidance for RFdiffusion}
\title{\papername}
\ifworkshopreview
  \newcommand{\paperauthor}{Anonymous authors}
  \author{\paperauthor}
\else
  \newcommand{\paperauthor}{Xingyuan Zhang}
\author{\paperauthor\\
Department of Chemistry, Wu Tsai Neurosciences Institute, Stanford University\\
\texttt{xingyuanzhang@stanford.edu}}

\fi
\hypersetup{pdftitle={\papername},pdfauthor={\paperauthor},
   pdfsubject={Shared-pose binder design across homologous receptors},
   pdfkeywords={protein design, diffusion models, multistate design, BAR domains}}
\begin{document}
\maketitle
\begin{abstract}
A binder designed for one receptor can clash with a close homolog.
We introduce group-wise geometric guidance, an inference-time method
that lets several receptors steer a single RFdiffusion trajectory
without retraining. One parent receptor conditions the network, and
a smooth maximum over aligned receptors directs backbone updates
toward the least compatible surfaces. Adding a receptor requires no additional
denoiser call. In a shifted-target control, the smooth maximum lowered
auxiliary loss in all four matched seeds, compared with one of four for
averaging. In a matched run with BIN1, BIN2 and BIN3, worst auxiliary
loss fell by 26.1\% while parent loss rose by 0.18621.
We then evaluated one shared sequence in each of nine groups of BAR-domain
homologs. AlphaFold~3 predictions met all three confidence criteria for
34 of 37 target states (91.9\%). In seven groups, a single sequence
met the criteria across every homolog tested.
\end{abstract}

\section{Introduction}
A binder that recognizes several paralogs could probe a shared function
with a single reagent. RFdiffusion generates a binder backbone against
a target structure \citep{watson2023}. If the other targets enter only
during screening, the backbone already constrains which surfaces the
binder can reach. We ask how to use those targets while the backbone forms.

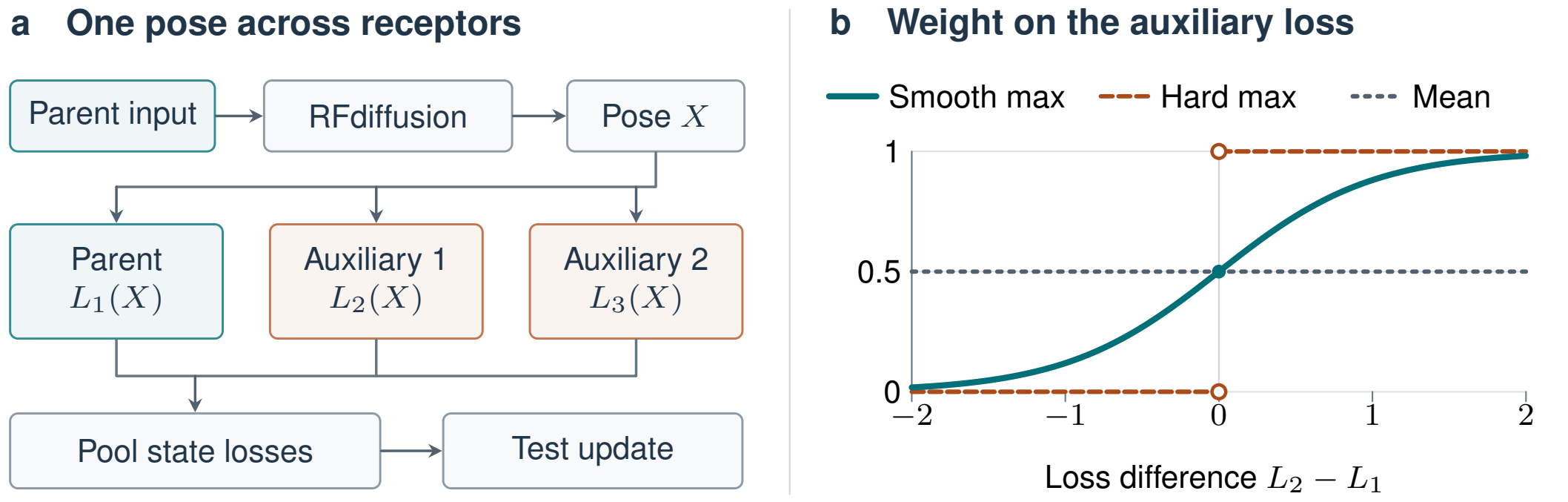
\begin{figure}[!ht]
\centering
\begin{tikzpicture}[x=1pt,y=1pt,font=\sffamily\fontsize{8}{9.5}\selectfont,
  line cap=round,line join=round,>=Stealth,
  edge/.style={draw=ink!78,line width=.65pt,-{Stealth[length=3.5pt,width=3.5pt]}},
  flow/.style={draw=ink!68,line width=.65pt},
  block/.style={rounded corners=2pt,minimum height=18pt,align=center,inner sep=2pt,
      draw=ink!50,fill=ink!3,text=ink,line width=.55pt},
  own/.style={block,draw=primary!80,fill=primary!6},
  alt/.style={block,draw=auxiliary!75,fill=auxiliary!6},
  heading/.style={anchor=west,inner sep=0pt,font=\sffamily\bfseries\fontsize{9}{10}\selectfont,text=ink}]
  \node[heading] at (0,119) {a\quad One pose across receptors};
  \node[heading] at (208,119) {b\quad Weight on the auxiliary loss};
  \draw[ink!20] (198,0) -- (198,123);
  \node[own,minimum width=52pt] (p) at (26,96) {Parent input};
  \node[block,minimum width=63pt] (r) at (96,96) {RFdiffusion};
  \node[block,minimum width=45pt] (x) at (164,96) {Pose $X$};
  \draw[edge] (p) -- (r);
  \draw[edge] (r) -- (x);
  \draw[flow] (x.south) -- (164,78) -- (27,78);
  \node[own,minimum width=54pt,minimum height=29pt] (a) at (27,54) {Parent\\$L_1(X)$};
  \node[alt,minimum width=54pt,minimum height=29pt] (b) at (93,54) {Auxiliary 1\\$L_2(X)$};
  \node[alt,minimum width=54pt,minimum height=29pt] (c) at (159,54) {Auxiliary 2\\$L_3(X)$};
  \foreach \v/\w in {27/a,93/b,159/c}{\draw[edge] (\v,78) -- (\w.north);}
  \draw[flow] (a.south) -- (27,30) -- (159,30) -- (c.south);
  \draw[flow] (b.south) -- (93,30);
  \node[block,minimum width=94pt,minimum height=19pt] (m) at (47,11) {Pool state losses};
  \node[block,minimum width=76pt,minimum height=19pt] (u) at (148,11) {Test update};
  \draw[edge] (47,30) -- (m.north);
  \draw[edge] (m) -- (u);
  \begin{scope}[shift={(208,0)}]
    \draw[primary,line width=1.55pt] (0,101) -- (12,101);
    \node[anchor=west,inner sep=0pt] at (15,101) {Smooth max};
    \draw[auxiliary,line width=1.1pt,dash pattern=on 3pt off 1.5pt] (69,101) -- (81,101);
    \node[anchor=west,inner sep=0pt] at (84,101) {Hard max};
    \draw[ink!78,line width=1.15pt,dotted] (133,101) -- (145,101);
    \node[anchor=west,inner sep=0pt] at (148,101) {Mean};
    \begin{scope}[shift={(21,26)},x=39pt,y=61pt]
      \foreach \y/\n in {0/0,0.5/0.5,1/1}{
        \draw[ink!15,thin] (0,\y) -- (4,\y);
        \node[anchor=east,inner sep=2.5pt] at (0,\y) {\n};}
      \draw[ink!20] (2,0) -- (2,1);
      \foreach \x/\n in {0/-2,1/-1,2/0,3/1,4/2}{
        \draw[ink!65] (\x,0) -- ++(0,-.04);
        \node[anchor=north,inner sep=3pt] at (\x,0) {$\n$};}
      \draw[ink!70,thin] (0,0) -- (0,1);
      \draw[ink!78,line width=1.1pt,dotted] (0,.5) -- (4,.5);
      \draw[auxiliary,line width=1.15pt,dash pattern=on 3pt off 1.5pt] (0,0) -- (2,0) (2,1) -- (4,1);
      \foreach \yy in {0,1}{\draw[auxiliary,fill=white,line width=.85pt] (2,\yy) circle[radius=1.75pt];}
      \draw[primary,line width=1.55pt] plot[smooth,domain=0:4,samples=85] (\x,{1/(1+exp(-2*(\x-2)))});
      \fill[primary] (2,.5) circle[radius=1.75pt];
    \end{scope}
    \node[anchor=south,inner sep=.3pt] at (98,0) {Loss difference $L_2-L_1$};
  \end{scope}
\end{tikzpicture}
\caption{\textbf{Group-wise guidance.} \textbf{a}, One RFdiffusion proposal is scored
against a parent and two auxiliaries. An accepted update feeds the next step.
\textbf{b}, For two states, the smooth maximum ($\tau=0.5$) shifts weight
continuously toward the higher loss. The hard maximum switches at equality.}
\label{fig:guide}
\end{figure}

Multistate sequence diffusion can encode multiple folds \citep{lisanza2025}.
Chamaileon co-designs sequences and structures across contexts \citep{cao2026},
while FlexEvo targets robustness to unseen conformations \citep{zeng2026}.
We focus on known homologs with aligned surface patches. At each step,
RFdiffusion proposes one pose that we score against every receptor
(Figure~\ref{fig:guide}). With no separate docking search for each
homolog, we can isolate how the choice of aggregation rule affects the
resulting backbone.

\clearpage
\section{Guiding one backbone across aligned receptors}
\label{sec:method}
\paragraph{Asymmetric conditioning.}
A group consists of $K$ pre-aligned receptor structures and a set of hotspots
$\mathcal H_i$ on each receptor $i$. Only the parent ($i=1$) supplies the
receptor contig and hotspot identities to RFdiffusion. All $K$ receptors,
including the parent, contribute to the external objective. We check
hotspot alignment before sampling and use mapped parent \ca{} atoms to
recover the translation into the sampler frame. Applying the same
translation to every receptor preserves their relative poses. We never
refit the binder to individual receptors.

\paragraph{Interface geometry.}
For binder coordinates $X$, let $d_{ih}$ be the distance from hotspot
$h$ to the nearest binder residue, measured between \ca{} atoms. For each binder backbone
atom $a$, let $v_{ia}$ be its distance to the nearest backbone atom of
receptor $i$. Both backbones comprise N, \ca{} and C atoms. With
$\pos{z}=\max(z,0)$ and logistic function $\sigma$, we compute
\begin{equation}
\begin{aligned}
H_i &= \operatorname{mean}_{h\in\mathcal H_i}\pos{d_{ih}-r_c}^{2},
& C_i &= \operatorname{mean}_{a}\pos{r_x-v_{ia}}^{2},\\
R_i &= \operatorname{mean}_{h\in\mathcal H_i}
  \sigma\bigl((r_c-d_{ih})/s\bigr),
& L_i &= w_h H_i+w_x C_i-w_r R_i .
\end{aligned}
\label{eq:loss}
\end{equation}
$H_i$ penalizes distant hotspots and $C_i$ penalizes close backbone
contacts. Inside the contact radius a hotspot contributes zero to
$H_i$, but its distance still affects the smooth reward $R_i$. We set
$r_c=8\ang$, $r_x=2.5\ang$, $s=0.75\ang$ and $(w_h,w_x,w_r)=(1,2,0.5)$.

\paragraph{Weighting the states.}
We compare the mean and hard maximum of the state losses with the
normalized smooth maximum
\begin{equation}
 A_\tau(X)=\tau\log\!\left(\frac{1}{K}\sum_{i=1}^{K}e^{L_i(X)/\tau}\right),
 \qquad
 \frac{\partial A_\tau}{\partial L_i}
 =\frac{e^{L_i/\tau}}{\sum_{j=1}^{K}e^{L_j/\tau}} .
\label{eq:pool}
\end{equation}
Normalization returns the common loss when all states agree. We use
$\tau=0.5$. For two states separated by one loss unit, the higher-loss
state receives 88.1\% of the gradient weight. The optional orientation
term is disabled throughout.

\paragraph{Bounded coordinate updates.}
After each nonterminal proposal, we differentiate the pooled loss $A$
with respect to a translation for each generated residue. All atoms of
a residue move together. We clip the joint gradient norm to 1 and scale
the negative gradient by
\begin{equation}
 \eta_t=0.05\left[\tfrac14+\tfrac34
       \sin\!\left(\pi\,\frac{T-t}{T-t_f}\right)\right],
 \qquad t>t_f ,
\label{eq:schedule}
\end{equation}
where $T$ and $t_f$ are the first and last reverse steps. We cap each
displacement at $0.1\ang$ and test the full, half and quarter displacements
in order. We accept the first finite candidate $X'$ satisfying
\begin{equation}
 \Delta A\le 10^{-6},\qquad
 \max_i\Delta C_i\le 0.01\ang^2,\qquad
 \max_j|\Delta\ell_j|\le 0.05\ang ,
\label{eq:guard}
\end{equation}
where $\Delta$ denotes the change from $X$ to $X'$.
The clash bound applies to the unweighted penalty of each state.
Here $\ell_j$ is the length of the peptide bond between $\mathrm{C}_j$
and $\mathrm{N}_{j+1}$. If all trials fail, we retain the original proposal.
The adapter leaves receptor coordinates and the terminal prediction intact.

\paragraph{Matched readouts.}
For scoring, we register a copy of each terminal structure by a rigid fit
of its parent anchors. We track parent loss $\ptloss$, worst auxiliary
loss $\aux=\max_{i>1} L_i$ and minimum auxiliary hotspot coverage
\begin{equation}
 q_{\min}=\min_{i>1}q_i,\qquad
 q_i=\frac{1}{|\mathcal H_i|}
     \sum_{h\in\mathcal H_i}\mathbf 1\!\left\{d_{ih}\le r_c\right\}.
\label{eq:coverage}
\end{equation}
Each hotspot counts at most once. The parent-only control uses identical
scoring with external updates disabled. We report guided minus parent-only
values for the same seed and stopping step.\ifsupplement{} Appendix~\ref{app:setup}
gives the registration criteria and structural inputs.\fi

\clearpage
\section{Matched tests of geometric guidance}
\label{sec:tests}
\subsection{A shifted target isolates the effect of aggregation}
We translated a copy of the Top7 parent (PDB 1QYS, residues A14--A36)
\citep{kuhlman2003} by $1.5\ang$ along $x$. This changed the required
contact positions while preserving the fold and hotspot identities.
At seed~0, disabling guidance reproduced the original RFdiffusion PDB
byte for byte.

We ran all four arms at seeds 0--3 on a reduced 15-step schedule, stopping
after four reverse calls ($t=15,\ldots,12$). All pairs passed registration.
Both maximum-based rules lowered auxiliary loss at every seed. The mean
did so once (Table~\ref{tab:smoke}). Each rule accepted all 12 nonterminal
updates (three per seed), so acceptance frequency cannot explain the
difference.

\begin{table}[!ht]
\centering
\caption{\textbf{Shifted Top7 control at $t=12$.} Changes are guided minus
parent-only. \emph{Improved} counts seeds with $\Delta\aux<0$. Bold marks the
lowest median in each loss column.}
\label{tab:smoke}
\small
\begin{tabular*}{\linewidth}{@{\extracolsep{\fill}}lrrrr@{}}
\toprule
Aggregation & Improved & Median $\Delta\aux$ & Median $\Delta L_1$ & Accepted\\
\midrule
Mean & 1/4 & $+0.0534$ & $+0.0625$ & 12/12\\
Smooth maximum & 4/4 & $\mathbf{-1.1031}$ & $-0.1624$ & 12/12\\
Hard maximum & 4/4 & $-0.9994$ & $\mathbf{-0.2347}$ & 12/12\\
\bottomrule
\end{tabular*}
\end{table}

\begin{figure}[!ht]
\centering
\begin{tikzpicture}[x=1pt,y=1pt,font=\sffamily\fontsize{8}{9}\selectfont,
    line join=round,line cap=round]
  \newcommand{\meanpt}[2]{\draw[draw=ink,fill=white,line width=1.05pt] (#1-2.1,#2-2.1) rectangle (#1+2.1,#2+2.1);}
  \newcommand{\smoothpt}[2]{\fill[primary] (#1,#2) circle[radius=2.6pt];}
  \newcommand{\hardpt}[2]{\draw[draw=auxiliary,fill=white,line width=1.0pt] (#1,#2+2.7) -- (#1+2.7,#2) -- (#1,#2-2.7) -- (#1-2.7,#2) -- cycle;}
  \node[anchor=west,text=ink,font=\sffamily\bfseries\fontsize{8}{9}\selectfont] at (0,88) {Seed};
  \smoothpt{53}{88}
  \node[anchor=west] at (57,88) {Smooth maximum};
  \hardpt{151}{88}
  \node[anchor=west] at (155,88) {Hard maximum};
  \meanpt{239}{88}
  \node[anchor=west] at (243,88) {Mean};
  \draw[ink!60,line width=.7pt,dash pattern=on 2pt off 1.5pt] (303,88)--(315,88);
  \node[anchor=west] at (317,88) {Parent only};
  \foreach \n in {-1.5,-1.0,-0.5,0,0.5}{
    \pgfmathsetmacro{\xx}{280+160*\n}
    \draw[ink!16,line width=.5pt] (\xx,24) -- (\xx,78);
    \node[anchor=north,inner sep=1pt] at (\xx,21) {$\n$};
  }
  \draw[ink!63,line width=.7pt,dash pattern=on 2pt off 1.5pt] (280,24) -- (280,78);
  \foreach \seed/\mn/\sm/\hm in
    {0/0.0933/-1.1935/-1.1495,1/0.0134/-1.0127/-0.8691,
     2/0.5205/-1.4018/-1.0113,3/-0.0259/-0.9293/-0.9875}{
    \pgfmathsetmacro{\yy}{72-14*\seed}
    \pgfmathsetmacro{\mx}{280+160*\mn}
    \pgfmathsetmacro{\sx}{280+160*\sm}
    \pgfmathsetmacro{\hx}{280+160*\hm}
    \node at (12,\yy) {$\seed$};
    \draw[ink!13,line width=.45pt] (31,\yy) -- (380,\yy);
    \draw[ink!40,line width=.7pt] ({min(\sx,\hx)},\yy) -- (\mx,\yy);
    \meanpt{\mx}{\yy}
    \smoothpt{\sx}{\yy}
    \hardpt{\hx}{\yy}
  }
  \node[inner sep=0pt,anchor=south] at (201,-1) {Change in auxiliary loss relative to parent-only sampling};
\end{tikzpicture}
\caption{\textbf{Paired effects of aggregation.} Each row compares the same
seed across rules at $t=12$. Points left of zero indicate lower auxiliary loss.}
\label{fig:seeds}
\end{figure}
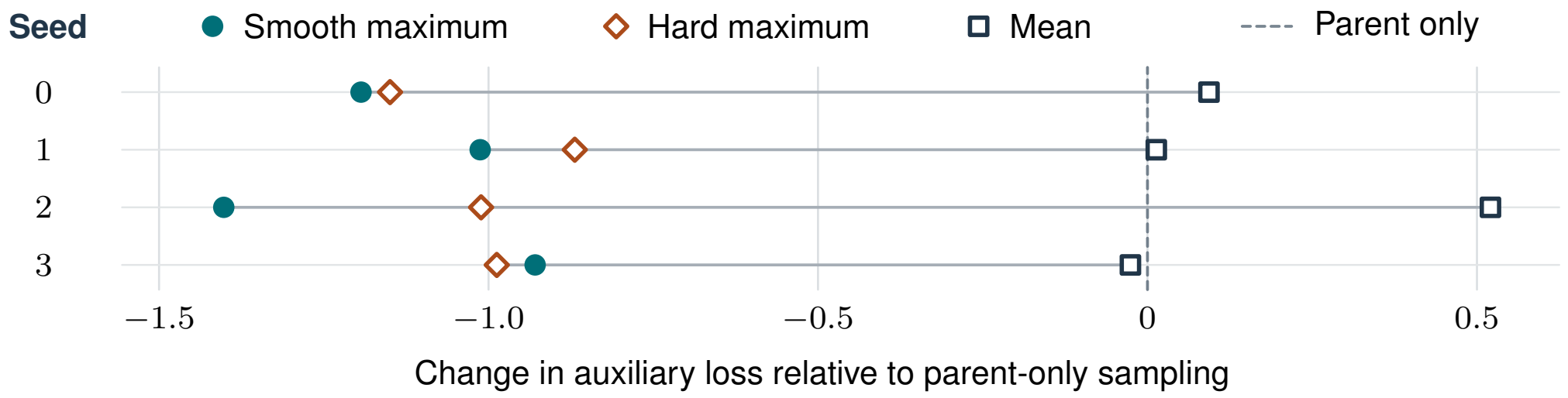

The smooth maximum outperformed the hard maximum on auxiliary loss
in three pairs (Figure~\ref{fig:seeds}), with a median paired difference
of $-0.0938$. The hard maximum gave the largest median reduction in
parent loss. Coverage was unchanged in all pairs. In a separate seed-0 run
to $t=1$, auxiliary loss changes were $+5.0106$ (mean), $-1.2718$ (smooth
maximum) and $-0.9182$ (hard maximum). Each guided arm accepted 14/14 updates.

\subsection{A shared pose across BIN1, BIN2 and BIN3}
Using US-align correspondences \citep{zhang2022}, we aligned BIN2 and
BIN3 to BIN1 \citep{bin1pdb,bin2pdb,bin3afdb}. The \ca{} RMSDs over four
exposed hotspots were $0.59\ang$ for BIN2 and $0.65\ang$ for BIN3.
We matched inputs, checkpoint and seed~0 at each stopping step.
BIN3 had the higher auxiliary loss in both arms at both endpoints.

\begin{table}[!ht]
\centering
\caption{\textbf{BIN homologs at seed 0.} Both arms report $\aux$ on a
15-step schedule. The stopping step sets the guidance scale through Eq.~\eqref{eq:schedule}.}
\label{tab:bin}
\small
\begin{tabular*}{\linewidth}{@{\extracolsep{\fill}}lrrrrr@{}}
\toprule
Stop & Parent only & Smooth maximum & $\Delta\aux$ & $\Delta L_1$ & Accepted\\
\midrule
$t=12$ & 2.49256 & 1.42250 & $-1.07006$ & $+0.06632$ & 3/3\\
$t=1$  & 5.73584 & 4.23762 & $-1.49822$ & $+0.18621$ & 14/14\\
\bottomrule
\end{tabular*}
\end{table}

At $t=1$, guidance reduced the worst auxiliary loss from 5.73584 to
4.23762 (26.1\%) while raising the parent loss by 0.18621
(Table~\ref{tab:bin}). Minimum auxiliary coverage was zero in both arms.
In each case, at least one auxiliary had no hotspot within $8\ang$ of a
binder \ca{} atom.

\clearpage
\section{One binder sequence per group of BAR-domain homologs}
\label{sec:screen}
We chose Bin/amphiphysin/Rvs (BAR) domain proteins because related
members share membrane-binding properties and participate in overlapping
pathways for membrane remodeling, trafficking and signaling
\citep{carman2018}. We organized 37 target states into nine groups of
three to eight homologs. For each group, we generated 10 backbones with
group-wise guidance and designed 20 candidate sequences in total with
ProteinMPNN \citep{dauparas2022}. We used the same selected binder sequence
for every target in a group and predicted each complex separately with
AlphaFold~3 (AF3) \citep{abramson2024}.

\paragraph{Confidence criteria.}
We divided the AF3 predicted local distance difference test score
(pLDDT) by 100 to express it on a 0--1 scale. The interface predicted
TM-score (ipTM) is dimensionless. We retained interchain predicted
aligned error (ipAE) in angstroms. A state passed if
$\mathrm{pLDDT}\geq0.80$, $\mathrm{ipTM}\geq0.80$ and
$\mathrm{ipAE}\leq10\ang$ in the same complex prediction. A group passed
only if every state passed with the same sequence.

\begin{table}[!ht]
\centering
\caption{\textbf{AF3 confidence for one sequence per group.}
\emph{Pass} counts states meeting all criteria. Extrema can come from different
states. Bold values fall outside the cutoffs.}
\label{tab:bar}
\small
\renewcommand{\arraystretch}{1.10}
\begin{tabular*}{\linewidth}{@{\extracolsep{\fill}}llrrrr@{}}
\toprule
Group & Parent & Pass & Min.\ pLDDT & Min.\ ipTM & Max.\ ipAE (\AA)\\
\midrule
BIN & BIN1 & 3/3 & 0.881 & 0.832 & 7.89\\
Endophilin & Endophilin-A1 & 5/5 & 0.843 & 0.958 & 9.61\\
ASAP & ASAP1 & 3/3 & 0.859 & 0.898 & 6.56\\
ACAP & ACAP1 & 3/3 & 0.918 & 0.805 & 7.64\\
Toca/FBP17/CIP4 & Toca1 & 3/3 & 0.805 & 0.928 & 9.30\\
PACSIN & PACSIN1 & 3/3 & 0.816 & 0.896 & 7.34\\
SNX & SNX1 & 6/8 & \textbf{0.770} & \textbf{0.787} & \textbf{11.49}\\
srGAP & srGAP1 & 4/5 & \textbf{0.709} & 0.939 & \textbf{10.86}\\
ARHGAP & ARHGAP4 & 4/4 & 0.902 & 0.853 & 7.28\\
\bottomrule
\end{tabular*}
\end{table}

\paragraph{Breadth across homologs.}
Overall, 34 of 37 states (91.9\%) passed, and seven of nine sequences
met the criteria for every member of their group (Table~\ref{tab:bar}).
The endophilin sequence passed for all five targets. The three failures
were confined to SNX (two) and srGAP (one). In srGAP, even the lowest
ipTM was 0.939, yet one complex missed both the pLDDT and ipAE cutoffs.
An ipTM-only screen would have classified the entire group as passing.

\section{Discussion}
Scoring one pose against several receptors lets a local geometric
conflict influence the next denoising step. In the shifted control,
both maximum-based rules improved auxiliary geometry more consistently
than averaging. In the matched BIN comparison, lower loss for BIN3 came
at a cost to BIN1. When preserving parent geometry is essential, the
acceptance rule in Eq.~\eqref{eq:guard} could also bound the increase
in parent loss at each step.

The BIN result also shows why coverage matters alongside a continuous
loss. For example, moving a hotspot's nearest binder \ca{} atom from
$12\ang$ to $9\ang$ reduces its squared distance penalty from
$16\ang^2$ to $1\ang^2$. The hotspot still lies outside the
$8\ang$ contact radius. Tracking both quantities distinguishes progress
toward the surface from reaching the intended sites.

The BAR screen asks whether one sequence can accommodate an entire
group. AF3 can predict a distinct pose for each homolog, so the 91.9\%
pass fraction measures prediction confidence across targets for the
nine selected sequences. Larger groups present more opportunities for
a single state to miss a cutoff. In a post hoc analysis with no
reselection, every ASAP and ARHGAP complex still passed at pLDDT and
ipTM cutoffs of 0.85 and an ipAE ceiling of $8\ang$\ifsupplement{}
(Appendix~\ref{app:sensitivity})\fi. These two designs are priorities for
measuring affinity across homologs and testing whether they recognize
a conserved surface.

\clearpage
\begingroup
\setlength{\bibsep}{7pt plus 1pt minus 1pt}
\providecommand{\doi}[1]{\href{https://doi.org/#1}{\mbox{doi:\,#1}}}
\bibliographystyle{unsrtnat}
\bibliography{references}
\endgroup
\ifsupplement
\clearpage
\appendix
\section{Sampling and structural inputs}
\label{app:setup}
\paragraph{Sampler and registration.}
The adapter (RFD Multi-state v0.1.0) wraps the RFdiffusion sampler at
revision \texttt{86507b6538f51fce57b5a72477165f03999ed7ae}.
It supports one continuous generated chain and a fixed receptor.
The default pre-alignment checks bound the displacement of hotspot
centroids by $2\ang$ and the angle between well-defined principal axes
by $20^\circ$. With ordered correspondences, the optional paired
hotspot RMSD limit is $2\ang$. The adapter applies no automatic
superposition during these checks.

At initialization, at least three noncollinear parent \ca{} anchors
determine the common translation. Its maximum residual must be at most
$0.05\ang$. The same limit applies to fixed-anchor drift before the
terminal step. At the terminal step, a rigid fit maps predicted parent
anchors to the initial frame for scoring. We exclude a pair if either
fit is degenerate, its RMSD exceeds $0.5\ang$, or its maximum residual
exceeds $1.5\ang$. The fit leaves the output structure unchanged.

\paragraph{Shifted Top7 control.}
We generated 16 residues against the parent segment A14--A36 with
hotspots A17, A22 and A32 in both states.
Both matched tests used 15 steps in place of the checkpoint's
50-step default. Table~\ref{tab:seeds} reports the two stopping points
separately because the stopping step affects earlier guidance scales
through Eq.~\eqref{eq:schedule}.

\begin{table}[!ht]
\centering
\caption{\textbf{Top7 auxiliary loss changes by seed.} Each entry is the
guided endpoint minus the parent-only endpoint. The seed-0 replay at
$t=1$ is separate from the four pairs used in Table~\ref{tab:smoke}.}
\label{tab:seeds}
\small
\begin{tabular*}{0.94\linewidth}{@{\extracolsep{\fill}}lrrrr@{}}
\toprule
Stop & Seed & Mean & Smooth maximum & Hard maximum\\
\midrule
$t=12$ & 0 & $+0.0933$ & $-1.1935$ & $-1.1495$\\
       & 1 & $+0.0134$ & $-1.0127$ & $-0.8691$\\
       & 2 & $+0.5205$ & $-1.4018$ & $-1.0113$\\
       & 3 & $-0.0259$ & $-0.9293$ & $-0.9875$\\
\midrule
$t=1$ & 0 & $+5.0106$ & $-1.2718$ & $-0.9182$\\
\bottomrule
\end{tabular*}
\end{table}

\paragraph{BIN alignment and patch selection.}
We used chain A of BIN1 (PDB 2FIC) and BIN2 (PDB 4AVM), and the
predicted BIN3 monomer (AF-Q9NQY0-F1, version 6).
We refitted rigid transformations to the \ca{} pairs from US-align.
BIN2 and BIN3 aligned to BIN1 with RMSDs of $1.18\ang$ and $2.23\ang$.
Before sampling, we selected corresponding sites with residue
solvent-accessible area of at least $30\ang^2$ in all three structures,
mapped \ca{} distances to BIN1 of at most $2.5\ang$, and BIN3
confidence of at least 80 on the original 0--100 scale
(Table~\ref{tab:sites}).

\begin{table}[!ht]
\centering
\caption{\textbf{BIN hotspot correspondence.} Each column identifies one
aligned site. Residue labels use chain A and each input's own numbering.}
\label{tab:sites}
\small
\begin{tabular*}{0.94\linewidth}{@{\extracolsep{\fill}}llrrrr@{}}
\toprule
Receptor & Structure & Site 1 & Site 2 & Site 3 & Site 4\\
\midrule
BIN1 (parent) & 2FIC & A129 & A134 & A137 & A141\\
BIN2 & 4AVM & A118 & A123 & A126 & A130\\
BIN3 & AF-Q9NQY0-F1 & A104 & A109 & A112 & A116\\
\bottomrule
\end{tabular*}
\end{table}

The BIN1 contig \texttt{40-40/0 A104-167} specifies 40 generated
residues and 64 parent residues. The geometric objective scores the
complete prepared monomer crops, including atoms outside the conditioning
segment. Both seed-0 endpoint comparisons passed terminal registration.

\section{Sensitivity of the group screen to the confidence cutoffs}
\label{app:sensitivity}
We changed one cutoff at a time using the group extrema in
Table~\ref{tab:bar}. Four groups passed every state when we raised
the pLDDT threshold to 0.85. Five passed when we raised the ipTM
threshold to 0.85, and five when we lowered the ipAE ceiling to $8\ang$.
Only ASAP and ARHGAP passed all three stricter criteria together.

\fi
\end{document}